\documentclass[11pt]{article}
\usepackage[T1]{fontenc}
\usepackage[utf8]{inputenc}
\usepackage{lmodern}
\usepackage[margin=1in]{geometry}
\usepackage{amsmath,amssymb,amsthm,booktabs,float,graphicx,microtype}
\usepackage[font=small,labelfont=bf]{caption}
\usepackage[authoryear,round]{natbib}
\usepackage{xcolor}
\definecolor{link}{HTML}{1F4E8C}
\usepackage[colorlinks=true,allcolors=link]{hyperref}
\hypersetup{
  pdftitle={A Tell Is Not a Cartel: When Informative Prices Look Like Algorithmic Collusion},
  pdfauthor={Rohan Pandey, Shree Murthy}}
\newtheorem{proposition}{Proposition}
\newtheorem{remark}{Remark}
\newcommand{\poolBlind}{\ensuremath{+0.24} (95\% CI \ensuremath{+0.10} to \ensuremath{+0.39})}
\newcommand{\exclBlind}{\ensuremath{+0.21} (95\% CI \ensuremath{+0.08} to \ensuremath{+0.35})}
\newcommand{\poolInf}{\ensuremath{+0.07} (95\% CI \ensuremath{-0.03} to \ensuremath{+0.16})}
\newcommand{\exclInf}{\ensuremath{+0.07} (95\% CI \ensuremath{-0.03} to \ensuremath{+0.16})}
\newcommand{\poolMsk}{\ensuremath{+0.23} (95\% CI \ensuremath{+0.17} to \ensuremath{+0.30})}
\newcommand{\exclMsk}{\ensuremath{+0.24} (95\% CI \ensuremath{+0.17} to \ensuremath{+0.31})}
\newcommand{\doseAsy}{\ensuremath{+0.01} (95\% CI \ensuremath{-0.09} to \ensuremath{+0.11})}

\newcommand{\fuAsyVsBlind}{\ensuremath{+0.04} (95\% CI \ensuremath{-0.15} to \ensuremath{+0.22})}

\newcommand{\fuAsyVsMsk}{\ensuremath{+0.09} (95\% CI \ensuremath{-0.10} to \ensuremath{+0.27})}
\newcommand{\fuAsyVsAsyp}{\ensuremath{+0.14} (95\% CI \ensuremath{-0.04} to \ensuremath{+0.31})}

\newcommand{\fuAsypVsMskp}{\ensuremath{+0.01} (95\% CI \ensuremath{-0.08} to \ensuremath{+0.10})}

\newcommand{\fuxAsyVsAsyp}{\ensuremath{+0.20} (95\% CI \ensuremath{+0.08} to \ensuremath{+0.33})}

\newcommand{\bothAsyVsBlind}{\ensuremath{+0.14} (95\% CI \ensuremath{+0.01} to \ensuremath{+0.27})}
\newcommand{\bothAsyVsInf}{\ensuremath{-0.05} (95\% CI \ensuremath{-0.17} to \ensuremath{+0.07})}
\newcommand{\bothAsyVsMsk}{\ensuremath{+0.18} (95\% CI \ensuremath{+0.06} to \ensuremath{+0.30})}

\newcommand{\fuShow}{\ensuremath{-0.009} (95\% CI \ensuremath{-0.015} to \ensuremath{-0.003})}

\title{\textbf{A Tell Is Not a Cartel:\\ When Informative Prices Look Like\\ Algorithmic Collusion}}
\author{%
  \href{https://rohan-pandey1729.github.io/developerFolio/}{Rohan Pandey}\\
  Independent Researcher\\
  \href{mailto:rpande.1729@gmail.com}{\texttt{rpande.1729@gmail.com}}
  \and
  Shree Murthy\\
  Independent Researcher\\
  \href{mailto:shreesmurthy@gmail.com}{\texttt{shreesmurthy@gmail.com}}}
\date{December 2026}

\begin{document}
\maketitle

\begin{abstract}
When one pricing algorithm knows more about demand than its rival, its prices can reveal what it knows. It is tempting to conclude that the algorithms coordinate by signalling: the rival's price becomes informative about demand, and profits fall when the signal is scrambled. We test this account with deep reinforcement learners in a continuous-time logit duopoly. We first prove that competitive prices pass through at most one fifth of a demand shift, while joint-monopoly prices pass through at least twice as much as competitive ones, and that short-sighted competitors leave the same informational traces as signalling firms. We then train zero-patience twins, which cannot collude by construction. They show \emph{more} information in the uninformed firm's price than patient learners ($0.78$ against $0.45$ nats) and broadly similar losses under scrambling, while earning less than competitive profits. Replacing only the price the rival sees, and not the price customers pay, changes the collusion index of finished policies by about $0.02$ or less in our baseline markets. The profit advantage of one-sided information is itself fragile: it is significant at all five noise levels in our main grid, but falls from $0.29$ to $0.04$ when one of them is repeated on fresh seeds, and it never reliably exceeds that of shared information. A placebo signal leaves open whether information matters during learning. On their own, informative prices are not evidence of collusion, and tests for signalling need a control that cannot collude.

\end{abstract}

\section{Introduction}

Pricing algorithms that learn by trial and error can settle on prices above the competitive level without being told to \citep{calvano2020,klein2021}. Firms rarely hold the same data, so a natural question is what happens when one of them knows more about demand. A tempting account is \emph{signalling}: the informed firm's price reveals what it knows, the uninformed firm learns to read it, and the two coordinate through the price itself. Three observations would seem to support this account. Profits are higher when one firm is informed, the uninformed firm's price carries information about demand it never saw, and profits fall when the signal is scrambled.

We set out to test this account and found that the last two observations do not bear on it, and that the first is not stable. In poker, a \emph{tell} reveals a player's hand without any intent to share it. A price can be a tell in the same way. The question we ask is therefore: \textbf{do prices that carry information mean prices that collude?} We study deep reinforcement learners in a continuous-time logit duopoly in which one firm sees a noisy demand signal, and we make four contributions.

\begin{enumerate}
\itemsep0pt
\item \textbf{A bound on what competitive prices can reveal} (Section~\ref{sec:theory}). In the logit duopoly, competitive prices pass at most one fifth of a demand shift through to prices, and joint-monopoly prices always pass through at least twice as much as competitive ones. We also show that short-sighted competitors leave the same informational traces as signalling firms.
\item \textbf{A control that cannot collude.} We train twins of every market whose learners put no weight on the future. They reproduce the informational evidence, more strongly than patient learners, while earning \emph{less} than competitive profits.
\item \textbf{A channel intervention.} We replace only the price the rival \emph{sees} and leave the price customers \emph{pay} unchanged. To our knowledge, earlier work on informed pricing algorithms does not separate the two.
\item \textbf{A replication with a placebo signal.} We repeat the key conditions on fresh seeds, and add markets in which the ``informed'' firm receives pure noise, with the analysis fixed in advance.
\end{enumerate}

Three conclusions follow. The evidence usually read as signalling does not identify collusion. Once learning is over, the information in the informed firm's price contributes almost nothing to profits. And the effect of one-sided information on profits is itself fragile: at the noise level we repeated, a gap of $0.29$ in the collusion index over uninformed markets shrinks to $0.04$ on fresh seeds, and one-sided information never reliably beats shared information. Whether information in prices matters \emph{while} policies are being learned remains open, and our estimates lean towards a positive effect that we cannot establish.

\section{Market, learners and information}
\label{sec:setup}

\paragraph{Market.} Two firms sell differentiated products at marginal cost $c=1$. Demand is the logit system of \citet{calvano2020} with a moving demand level $d_t$:
\begin{equation}
q_i = \frac{e^{(a+d_t-p_i)/\mu}}{1+\sum_{j} e^{(a+d_t-p_j)/\mu}},\qquad \pi_i=(p_i-c)\,q_i,\qquad a=2,\ \mu=\tfrac14 .
\label{eq:demand}
\end{equation}
The demand level follows an Ornstein--Uhlenbeck process, $\mathrm{d}d=-\theta d\,\mathrm{d}t+\sigma_d\,\mathrm{d}W$ with $\theta=0.05$ and $\sigma_d=0.1$, so its stationary standard deviation is $0.32$ and its time constant is $20$. Each firm reprices when its own rate-one Poisson clock rings, as in \citet{conjeaud2026asynchronous}, and its price stands until its next ring. Profits accrue continuously and are discounted at rate $\rho=0.05$.

\paragraph{Information.} At its ring a firm sees its own posted price and, depending on the condition, its rival's posted price and a signal $z=d_t+\varepsilon$ with $\varepsilon\sim\mathcal N(0,\sigma_z^2)$. We compare four conditions. In \emph{asymmetric} markets, only firm~2 sees $z$ and both see prices. In \emph{both informed} and \emph{neither informed} markets the signal is shared or absent. In \emph{rival price hidden} markets firm~2 is informed, but firm~1 cannot see firm~2's price, so there is no channel. We sweep $\sigma_z\in\{0.01,0.1,0.3,0.6,1\}$.

\paragraph{Learners.} Each firm runs its own DDPG learner \citep{lillicrap2016ddpg} on the semi-Markov problem formed by its successive rings. Firms share nothing. Actors start at the static Nash price. Every market runs for $200{,}000$ price changes, after which we freeze the policies and measure greedy play. Each learner conditions on current posted prices only, not on longer histories.

\paragraph{Zero-patience twins.} For every condition we also train a twin that is identical except that a firm's reward is its flow profit at the moment it posts, with no continuation value. A twin cannot value a rival's future reaction, so nothing it does can be a reward--punishment scheme. Varying patience is an established diagnostic \citep{calvano2020,asker2024}. We use it to ask which \emph{pieces of evidence} for signalling survive when collusion is impossible by construction.

\paragraph{Collusion index.} With static Nash and joint-monopoly profits $\pi^N(d),\pi^M(d)$ at the current demand level, we report
$\Delta=(\bar\pi-\overline{\pi^N(d_t)})/(\overline{\pi^M(d_t)}-\overline{\pi^N(d_t)})$,
where bars are time averages over the same demand path. Evaluating the anchors along the path avoids crediting a firm's ability to track demand as collusion.

\section{How much can a price reveal?}
\label{sec:theory}

Before asking whether an uninformed firm learns from its rival's price, it helps to know how much that price moves with demand. Write $D=a+d$ for the quality level, and let $p^N(D)$ and $p^M(D)$ be the symmetric static Nash and joint-monopoly prices. Let $q^N,q^M$ be the corresponding per-firm shares.

\begin{proposition}[Demand pass-through]
\label{prop:pass}
In the symmetric logit duopoly, for every $D$, $\mu>0$ and $c$,
\begin{equation}
\frac{\mathrm d p^N}{\mathrm d D}=\frac{q^N(1-2q^N)}{1-q^N-(q^N)^2}\le\frac15,
\qquad
\frac{\mathrm d p^M}{\mathrm d D}=2q^M,
\qquad
\frac{\mathrm d p^M}{\mathrm d D}\ge 2\,\frac{\mathrm d p^N}{\mathrm d D}.
\end{equation}
The bound $1/5$ is attained at $q^N=1/3$, and the factor $2$ is approached as $D\to-\infty$.
\end{proposition}

The proof is in Appendix~\ref{app:proofs}. A monopolist passes demand through one-for-one with its total market share. Competing firms pass through at most a fifth, because when demand rises the scarce customers are the rival's rather than the outside option's. At our parameters the two slopes are $0.088$ and $0.730$. A one-standard-deviation demand shift therefore moves the competitive price by about $0.03$, or $6\%$ of the Nash markup.

Two consequences matter below. First, prices that respond strongly to demand are a mark of joint pricing, and prices that do not respond are a poor channel. A strong response to demand is thus more naturally a \emph{result} of coordination than its cause. Second, the usual evidence for a signalling channel does not require coordination.

\begin{remark}[Competition leaves the same traces]
\label{rem:trace}
Hold beliefs about $d$ fixed. A myopic informed firm facing a fixed rival price responds to demand with slope $q_2(1-q_1-q_2)/(1-q_2)>0$, and a myopic uninformed firm responds to its rival's price with slope $q_1q_2/(1-q_1)>0$. In this static benchmark, whenever the signal is informative, firm~1's price therefore depends on demand through firm~2's price, so $I(d;p_1)>0$, and scrambling $z$ changes both prices and profits, although neither firm values the future. Because mutual information is unchanged by invertible rescaling of either variable, it also cannot tell a price that moves by a cent from one that moves by a dollar.
\end{remark}

\section{Results}
\label{sec:results}

The hypotheses, tests and corrections were written down and committed to version control before any main-grid market was trained. The unit of analysis is the seed ($20$ per condition for patient learners, $10$ for twins). Intervals are $95\%$ Student-$t$ intervals on differences between conditions within a seed, and $p$-values are Holm-corrected over the five noise levels.

\begin{figure}[t]
\centering
\includegraphics[width=\linewidth]{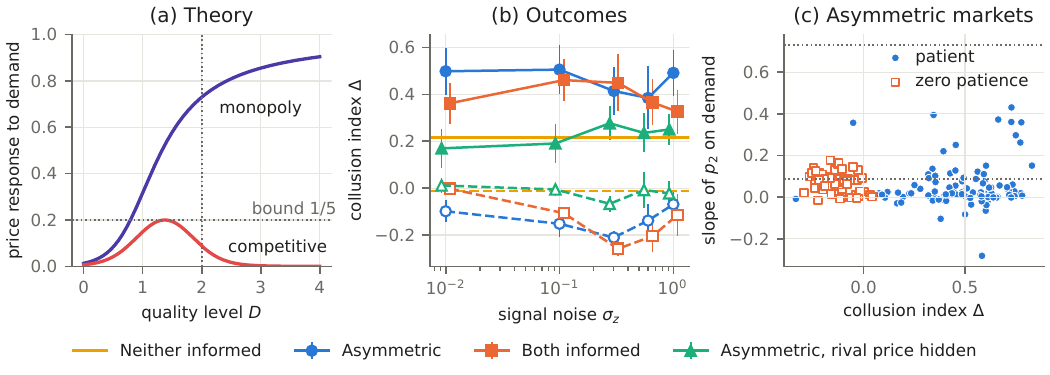}
\caption{\textbf{(a)} Response of the competitive and joint-monopoly price to demand; our markets are centred on $D=2$. \textbf{(b)} Collusion index by information condition. Solid lines are patient learners and dashed lines their zero-patience twins; bars are $95\%$ intervals. \textbf{(c)} Asymmetric markets, one point per market. Dotted lines mark the competitive ($0.088$) and monopoly ($0.730$) slopes.}
\label{fig:overview}
\end{figure}

\subsection{Main grid: higher profits, but not with better signals}

Patient learners in asymmetric markets reach $\Delta=0.46$ on average (Figure~\ref{fig:overview}b). This exceeds markets where neither firm is informed by \poolBlind{} and markets where the rival's price is hidden by \poolMsk{}. It does not clearly exceed markets where both firms are informed: \poolInf{}. Our first hypothesis required asymmetric markets to beat \emph{both} symmetric benchmarks at some noise level, and it is \textbf{not supported}: the gap to uninformed markets is significant at all five noise levels, the gap to informed markets at none (Table~\ref{tab:gaps}).

If signalling were responsible, a better signal should help. We see no sign of this in the main grid. Between the most and the least precise signal, $\Delta$ changes by \doseAsy{}. At $\sigma_z=1$ demand accounts for only $9\%$ of the signal's variance, yet the gap to uninformed markets is as large as at $\sigma_z=0.01$.

\subsection{The evidence for signalling appears where collusion cannot}

\begin{figure}[t]
\centering
\includegraphics[width=\linewidth]{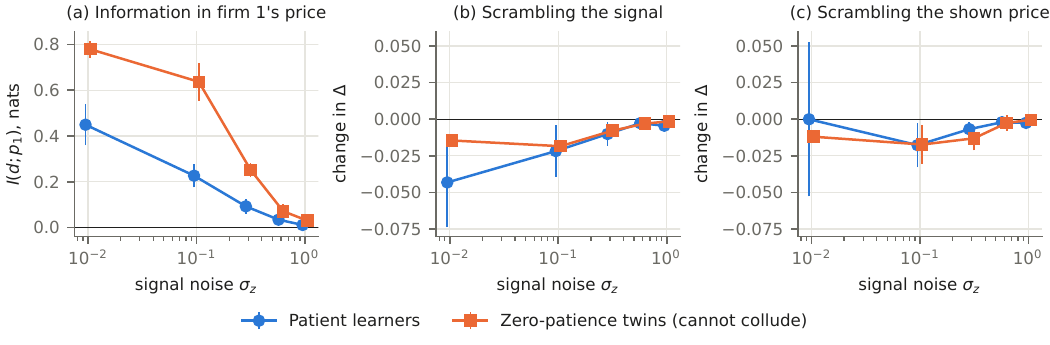}
\caption{Evidence usually read as signalling, in asymmetric markets. Zero-patience twins put no weight on the future and earn less than competitive profits, yet they show \textbf{(a)} more information about demand in the uninformed firm's price, and \textbf{(b, c)} effects of broadly similar size when the signal, or only the price shown to the rival, is scrambled.}
\label{fig:evidence}
\end{figure}

The uninformed firm's price does carry information about demand it never observes. $I(d;p_1)$ is above its shuffled null at every noise level except $\sigma_z=1$, and is indistinguishable from the null when the rival's price is hidden (Table~\ref{tab:signatures}). Our second hypothesis is \textbf{supported}.

But the same is true of the twins, which cannot collude, and more so (Figure~\ref{fig:evidence}a). At $\sigma_z=0.01$ the information is $0.78$ nats in twins and $0.45$ in patient markets, and at $\sigma_z=0.1$ it is $0.64$ against $0.23$. Meanwhile the twins' collusion index is $-0.13$. Among twins, seeing the informative price is associated with \emph{lower} profits than having it hidden. Information in the uninformed firm's price therefore tells us that the firm responds to its rival, as Remark~\ref{rem:trace} predicts, and nothing about whether the two coordinate.

Scrambling the signal does no better. It lowers $\Delta$ in patient asymmetric markets by $0.04$ at $\sigma_z=0.01$ and $0.02$ at $\sigma_z=0.1$, against $0.01$ and $0.02$ in twins. Our third hypothesis, that the loss is larger than when the rival's price is hidden, is \textbf{not supported in any meaningful sense}: after correction the difference is significant only at $\sigma_z=1$, where it is $0.005$.

\subsection{The channel itself contributes little}

A scramble changes both what customers pay and what the rival sees. Our intervention changes only the second. In patient markets the channel effect is $-0.018$ at $\sigma_z=0.1$, $-0.007$ at $\sigma_z=0.3$ and below $0.003$ in magnitude for noisier signals (Figure~\ref{fig:evidence}c). At $\sigma_z=0.01$ the estimate is zero but imprecise, with an interval of $\pm0.05$. Even that upper limit is well below the gap of $0.33$ between seeing and not seeing the rival's price at the same noise level. The intervention acts on finished policies, so it measures how much play relies on the channel, not whether information mattered while the policies were being learned. The next experiment addresses the latter. Appendix~\ref{app:robust} repeats the analysis with TD3, larger networks and other demand settings; the channel effect remains small wherever the index is well defined.

\subsection{Replication and a placebo signal}
\label{sec:followup}

The main grid left two concerns. All comparisons with uninformed markets reuse the same $20$ markets, and having a signal is confounded with having an extra input. After scoring the main grid, and before running anything further, we fixed a follow-up on $30$ fresh seeds. It repeats the four conditions at $\sigma_z=0.1$ and adds a placebo, in which the informed firm receives noise unrelated to demand.

\begin{table}[t]
\centering\small
\caption{Follow-up on $30$ fresh seeds. $p$-values are Holm-corrected over the six planned contrasts. The last column is a sensitivity check that drops the three markets in which a firm earned under a quarter of the competitive profit.}
\label{tab:followup}
\resizebox{\linewidth}{!}{\begin{tabular}{lllccc}
\toprule
Question & Contrast & & difference in $\Delta$ & $p$ & without failed markets \\
\midrule
F1 & asymmetric & $-$ neither informed & $+0.038$ {\scriptsize $[-0.147,\,+0.224]$} & 1.000 & $+0.106$ {\scriptsize $[-0.022,\,+0.234]$} \\
F1 & asymmetric & $-$ both informed & $-0.109$ {\scriptsize $[-0.290,\,+0.071]$} & 0.899 & $-0.047$ {\scriptsize $[-0.180,\,+0.086]$} \\
F1 & asymmetric & $-$ rival price hidden & $+0.086$ {\scriptsize $[-0.099,\,+0.270]$} & 1.000 & $+0.154$ {\scriptsize $[+0.031,\,+0.278]$} \\
F2 & asymmetric & $-$ asymmetric, placebo signal & $+0.137$ {\scriptsize $[-0.040,\,+0.314]$} & 0.619 & $+0.203$ {\scriptsize $[+0.079,\,+0.326]$} \\
F3 & asymmetric, placebo signal & $-$ neither informed & $-0.099$ {\scriptsize $[-0.192,\,-0.006]$} & 0.232 & $-0.109$ {\scriptsize $[-0.208,\,-0.010]$} \\
F4 & asymmetric, placebo signal & $-$ rival price hidden, placebo signal & $+0.009$ {\scriptsize $[-0.080,\,+0.098]$} & 1.000 & $+0.001$ {\scriptsize $[-0.094,\,+0.096]$} \\
\bottomrule
\end{tabular}
}
\end{table}

\textbf{The profit advantage of asymmetric markets does not replicate reliably} (Table~\ref{tab:followup}). The gap to uninformed markets falls from $+0.29$ to \fuAsyVsBlind{}, and the gap to hidden-price markets from $+0.32$ to \fuAsyVsMsk{}. Part of the change comes from a single market in which firm~1 learned to price at a loss ($\Delta=-1.43$), and part from uninformed markets doing better on the new seeds ($0.35$ against $0.22$). Combining both experiments at $\sigma_z=0.1$, after the fact, gives \bothAsyVsBlind{} over uninformed markets and \bothAsyVsMsk{} over hidden-price markets. The gap to markets where both firms are informed is \bothAsyVsInf{}, so one-sided information does not reliably beat shared information in either experiment.

\textbf{The placebo is inconclusive.} A real signal beats a placebo by \fuAsyVsAsyp{}, an interval that includes zero. Without the three failed markets the difference is \fuxAsyVsAsyp{}, and with a placebo signal, seeing the rival's price makes no detectable difference: \fuAsypVsMskp{}. Both patterns are what one would expect if information in prices helped coordination \emph{during learning}. But no planned contrast survives correction, and the main grid shows no loss when the signal is made nearly worthless. We therefore treat a learning-time role for information as an open question, not a finding.

\textbf{The channel effect does replicate.} In finished policies it is again small: \fuShow{}.

\subsection{What the learned prices look like}

High-$\Delta$ markets do not price like a cartel that shares demand information. A joint monopolist would move its price by $0.73$ per unit of demand. The informed firm's average slope is $0.13$ at $\sigma_z=0.01$ and below $0.06$ otherwise, and across asymmetric markets its rank correlation with $\Delta$ is weak (Figure~\ref{fig:overview}c). The learners hold prices high and fairly rigid instead of moving them together with demand.

Nor are these outcomes equilibria. In $98\%$ of patient markets at least one firm could gain more than $1\%$ by switching to a simple affine pricing rule against its frozen rival. In asymmetric markets the median gain is $9\%$ for firm~1 and $7\%$ for firm~2 (Table~\ref{tab:deviations}). Because we search only affine rules, these are lower bounds. The learned prices are supra-competitive, but they are not sustained by credible deterrence of every deviation, consistent with \citet{moraes2026deterrence}.

\section{Related work}
\label{sec:related}

\paragraph{Learned supra-competitive prices.} \citet{calvano2020} showed that Q-learners reach high prices in the logit duopoly we use, and \citet{klein2021} did so under sequential pricing. Later work extends this to imperfect monitoring \citep{calvano2021monitoring}, asynchronous clocks \citep{conjeaud2026asynchronous} and continuous control \citep{frick2026convergence}, while deep learners often stay closer to competition \citep{deng2025exploring}. A second line doubts that high prices reflect learned strategies: they can come from exploration design \citep{abada2023}, correlated play among bandits \citep{douglas2026illusion}, the learning protocol \citep{asker2024,denboer2022}, or policies that deter only naive deviations \citep{moraes2026deterrence}. \citet{arunachaleswaran2024threats} obtain high prices without threats, and \citet{hartline2026clarification} argues such outcomes are non-competitive but not collusive.

\paragraph{Demand information.} In theory, better demand forecasts can weaken collusion by sharpening the temptation to undercut \citep{rotemberg1986,miklosthal2019}, and firms with private information may coordinate by price leadership \citep{rotemberg1990leadership} or through richer schemes \citep{athey2001}. For learning agents, the direct antecedent is \citet[\S6.4]{ye2025shocks}: when only one tabular Q-learner observes a two-state demand shock, demand-contingent coordination disappears. \citet{wang2026disclosure} study public disclosure rules, \citet{sravon2025volatility} study volatility with shock-adjusted benchmarks, and \citet{loots2023} design an algorithm that infers a rival's data from its prices. \citet{xu2026data} find the opposite sign in a different setting: a learner with finer consumer segments induces its rival to keep prices high by ceding it segments. None of these separates what the rival \emph{observes} from what the informed firm \emph{charges}, which is the step our question requires.

\paragraph{Measuring communication.} In emergent communication, \citet{lowe2019pitfalls} distinguish positive signalling (messages depend on private state) from positive listening (messages change the receiver's behaviour) and recommend interventions; \citet{jaques2019influence} use counterfactual influence as a reward. Our intervention brings this distinction to markets, where the message is also a payoff-relevant price, so that an ordinary scramble changes the message and the competitive threat together.

\section{Discussion and limitations}
\label{sec:limits}

For researchers, the lesson is about evidence. Mutual information between private signals and rivals' prices, and profit losses under signal scrambling, are natural things to measure, and both are present when collusion is impossible by construction. We recommend reporting them next to a zero-patience control, and intervening on the observed price separately from the charged one. We also recommend fresh-seed replication. A gap that was significant at all five noise levels in a grid of $320$ markets, after correction, largely disappeared on $30$ new seeds, and all five comparisons had shared one set of baseline markets.

For policy, our results give no support for treating informative prices as a sign of collusion. They do not show that private data are harmless, because an effect during learning remains possible, and we would not extrapolate beyond the simple markets studied here.

\paragraph{Limitations.} (i) Policies condition on current prices only. Longer memory could support richer signalling, and we did not test recurrent learners. (ii) Learning had not fully settled: average prices were still rising slowly when training stopped (Appendix~\ref{app:diag}), so $\Delta$ describes behaviour at a fixed training budget. (iii) Outcomes vary widely across seeds, and sharing a seed barely correlates outcomes across conditions, so our experiments do not resolve differences of $0.1$ or less, and single failed markets can move a mean noticeably. (iv) Hiding the rival's price also removes the uninformed firm's ability to react to it at all. This comparison therefore cannot say which use of the observed price matters. (v) Zero-patience twins differ from patient learners in reward scale and learning problem as well as in foresight. They show that the evidence \emph{can} arise without collusion, which is all our argument needs. (vi) We study one demand system with two firms, and learners from one algorithmic family.

\paragraph{Use of AI tools.} We used a generative AI assistant (Anthropic's Claude) to help with code, experiments, proof checking and drafting. The authors take full responsibility for the content.

\bibliographystyle{plainnat}
\bibliography{references}

\appendix
\section{Proofs}
\label{app:proofs}

\paragraph{Proof of Proposition~\ref{prop:pass}.}
Normalise the value of the outside option to zero. The Nash condition $p-c=\mu/(1-q)$ and the monopoly condition $p-c=\mu/(1-2q)$ derived below each have exactly one symmetric solution, because the left side increases in $p$ and the right side decreases in $p$ through $q$. Own profit is single-peaked in own price for the same reason, so the Nash condition is sufficient, and with equal costs and qualities the joint optimum has equal prices. Both solutions are smooth in $D$ by the implicit function theorem. At a symmetric price $p$ let $x=e^{(D-p)/\mu}$, so $q=x/(1+2x)$ and $q_0=1-2q=1/(1+2x)$. Differentiating,
$\mathrm dq/\mathrm dD=q(1-2q)\,(1-p')/\mu$, where $p'=\mathrm dp/\mathrm dD$.

\emph{Nash.} The first-order condition is $p-c=\mu/(1-q)$. Hence
$p'=\frac{\mu}{(1-q)^2}\frac{q(1-2q)}{\mu}(1-p')=k(1-p')$ with $k=q(1-2q)/(1-q)^2$, so $p'=k/(1+k)=q(1-2q)/(1-q-q^2)$.
On $q\in(0,\frac12)$, $\mathrm dk/\mathrm dq=(1-3q)/(1-q)^3$, so $k$ is maximised at $q=\frac13$ with value $\frac14$, and $p'\le\frac15$. The bound is attained because $q^N$ takes every value in $(0,\frac12)$ as $D$ varies.

\emph{Monopoly.} Maximising $2(p-c)q$ over the common price gives $p-c=\mu/(1-2q)$. Hence $p'=\frac{2q}{1-2q}(1-p')$, so $p'=2q$.

\emph{Comparison.} Let $x$ and $y$ denote the values of $e^{(D-p)/\mu}$ at the monopoly and Nash prices, and let $T=(D-c)/\mu$. The two first-order conditions read
\begin{equation}
\ln x+1+2x=T,\qquad \ln y+\frac{1+2y}{1+y}=T .
\label{eq:foc}
\end{equation}
In terms of $y$, the Nash slope is $s=y/(1+3y+y^2)$. We must show $q^M=x/(1+2x)\ge s$, which rearranges to $x\ge x_0:=s/(1-2s)=y/(1+y+y^2)$, where $1-2s>0$ because $s\le\frac15$. The left side of the first equation in \eqref{eq:foc} increases in $x$, so it suffices that $\ln x_0+1+2x_0\le \ln y+(1+2y)/(1+y)$, that is,
\begin{equation}
\frac{2y}{1+y+y^2}-\ln(1+y+y^2)\le\frac{y}{1+y}.
\end{equation}
Since $\ln(1+w)\ge w/(1+w)$ for $w=y+y^2$, the left side is at most $y(1-y)/(1+y+y^2)$, and this is at most $y/(1+y)$ because $(1-y)(1+y)\le 1+y+y^2$. As $D\to-\infty$ we have $x,y\to0$ and $x/y\to1$ by \eqref{eq:foc}, so $2q^M/s\to2$. \hfill$\square$

\paragraph{Derivation of Remark~\ref{rem:trace}.}
Firm $i$'s best response satisfies $p_i=c+\mu/(1-q_i)$. For firm~2 with $p_1$ fixed, $\mu\,\mathrm dq_2/\mathrm dD=q_2(1-q_1-q_2)-q_2(1-q_2)p_2'$. Substituting into $p_2'=\frac{\mu}{(1-q_2)^2}\frac{\mathrm dq_2}{\mathrm dD}$ and solving gives $p_2'=q_2(1-q_1-q_2)/(1-q_2)$. For firm~1 with $D$ fixed, $\mu\,\mathrm dq_1/\mathrm dp_2=q_1q_2-q_1(1-q_1)\,\mathrm dp_1/\mathrm dp_2$, which gives $\mathrm dp_1/\mathrm dp_2=q_1q_2/(1-q_1)$. With uncertain demand the same comparative statics hold for a firm acting on a point belief. \hfill$\square$

\section{Training details}
\label{app:train}

\begin{table}[H]
\centering\small
\caption{Hyperparameters, main grid.}
\begin{tabular}{llll}
\toprule
Learner & DDPG, one per firm & Exploration noise & $0.15$ decaying to $0.01$ \\
Hidden layers & $2\times64$, ReLU, LayerNorm (first) & Decay & $0.99995$ per transition \\
Batch / buffer & $128$ / $50{,}000$ & Target averaging & $0.995$ \\
Learning rates & actor $3\!\cdot\!10^{-4}$, critic $10^{-3}$ & Warm-up & $1{,}000$ transitions \\
Price range & $[0.5,4]$ & Length & $200{,}000$ price changes \\
\bottomrule
\end{tabular}
\end{table}

Prices, signals and profits enter the networks on fixed scales; signals are standardised by their own stationary standard deviation. The actor learning rate was chosen in one calibration run on zero-patience symmetric markets by closeness to the analytic myopic equilibrium. That run also included four patient uninformed markets. No asymmetric market had been run when the analysis plan was fixed.

\paragraph{Measurement.} Policies are frozen and play greedily in $64$ parallel environments for $1{,}000$ price changes, of which $200$ are discarded. All interventions reuse the same random draws. The decoy signal comes from an independent demand path with the same law. Mutual information uses the estimator of \citet{kraskov2004} on ranks, at instants $40$ price changes apart, with a shuffled null. Deviations have the form $p=b_0+b_1(p_{\text{rival}}-\bar p_{\text{rival}})+b_2z$, restricted to what the firm observes. They are found by the cross-entropy method on discounted profit and scored on fresh draws.

\section{Main-grid tables}
\label{app:tables}

Tables~\ref{tab:levels}--\ref{tab:deviations} give the full results behind Section~\ref{sec:results}.

\begin{table}[H]
\centering\small
\caption{Collusion index $\Delta$ of patient learners: mean and $95\%$ interval over $20$ seeds.}
\label{tab:levels}
\begin{tabular}{lccc}
\toprule
$\sigma_z$ & Asymmetric & Both informed & Rival price hidden \\
\midrule
0.01 & $0.499$ {\scriptsize $[0.398,\,0.600]$} & $0.362$ {\scriptsize $[0.275,\,0.449]$} & $0.170$ {\scriptsize $[0.085,\,0.254]$} \\
0.1 & $0.506$ {\scriptsize $[0.401,\,0.611]$} & $0.461$ {\scriptsize $[0.373,\,0.550]$} & $0.191$ {\scriptsize $[0.108,\,0.274]$} \\
0.3 & $0.415$ {\scriptsize $[0.314,\,0.515]$} & $0.449$ {\scriptsize $[0.327,\,0.571]$} & $0.277$ {\scriptsize $[0.205,\,0.349]$} \\
0.6 & $0.385$ {\scriptsize $[0.250,\,0.519]$} & $0.366$ {\scriptsize $[0.268,\,0.464]$} & $0.236$ {\scriptsize $[0.153,\,0.319]$} \\
1 & $0.492$ {\scriptsize $[0.394,\,0.591]$} & $0.326$ {\scriptsize $[0.232,\,0.420]$} & $0.251$ {\scriptsize $[0.185,\,0.316]$} \\
any (neither informed) & \multicolumn{3}{c}{$0.216$ {\scriptsize $[0.080,\,0.352]$}} \\
\bottomrule
\end{tabular}

\end{table}

\begin{table}[H]
\centering\small
\caption{Difference in $\Delta$ between asymmetric markets and each comparison, with Holm-corrected $p$-values.}
\label{tab:gaps}
\resizebox{\linewidth}{!}{\begin{tabular}{lcccccc}
\toprule
$\sigma_z$ & vs.\ neither informed & $p$ & vs.\ both informed & $p$ & vs.\ rival price hidden & $p$ \\
\midrule
0.01 & $+0.283$ {\scriptsize $[+0.113,\,+0.452]$} & 0.010 & $+0.137$ {\scriptsize $[-0.002,\,+0.275]$} & 0.232 & $+0.329$ {\scriptsize $[+0.204,\,+0.454]$} & $<$0.001 \\
0.1 & $+0.290$ {\scriptsize $[+0.123,\,+0.457]$} & 0.009 & $+0.045$ {\scriptsize $[-0.106,\,+0.196]$} & 1.000 & $+0.315$ {\scriptsize $[+0.206,\,+0.425]$} & $<$0.001 \\
0.3 & $+0.199$ {\scriptsize $[+0.028,\,+0.369]$} & 0.049 & $-0.035$ {\scriptsize $[-0.212,\,+0.142]$} & 1.000 & $+0.138$ {\scriptsize $[-0.000,\,+0.276]$} & 0.101 \\
0.6 & $+0.169$ {\scriptsize $[+0.004,\,+0.333]$} & 0.049 & $+0.019$ {\scriptsize $[-0.148,\,+0.186]$} & 1.000 & $+0.149$ {\scriptsize $[-0.020,\,+0.319]$} & 0.101 \\
1 & $+0.276$ {\scriptsize $[+0.100,\,+0.452]$} & 0.012 & $+0.166$ {\scriptsize $[+0.003,\,+0.329]$} & 0.232 & $+0.242$ {\scriptsize $[+0.120,\,+0.364]$} & 0.002 \\
\bottomrule
\end{tabular}
}
\end{table}

\begin{table}[H]
\centering\small
\caption{Informational evidence and interventions. Slope$_1$ is the slope of the uninformed firm's price on demand. The channel effect replaces only the price shown to the rival; it is zero by construction when that price is hidden.}
\label{tab:signatures}
\resizebox{\linewidth}{!}{\begin{tabular}{llcccccll}
\toprule
 & & $\sigma_z$ & $I(d;p_2)$ & $I(d;p_1)$ & null & slope$_1$ & scramble effect on $\Delta$ & channel effect on $\Delta$ \\
\midrule
Asymmetric & patient & 0.01 & $0.96$ & $0.45$ & $0.01$ & $0.072$ & $-0.043$ {\scriptsize $[-0.074,\,-0.013]$} & $-0.000$ {\scriptsize $[-0.053,\,+0.053]$} \\
 &  & 0.1 & $0.43$ & $0.23$ & $0.00$ & $0.068$ & $-0.022$ {\scriptsize $[-0.039,\,-0.004]$} & $-0.018$ {\scriptsize $[-0.033,\,-0.003]$} \\
 &  & 0.3 & $0.14$ & $0.09$ & $0.00$ & $0.021$ & $-0.010$ {\scriptsize $[-0.018,\,-0.002]$} & $-0.007$ {\scriptsize $[-0.012,\,-0.002]$} \\
 &  & 0.6 & $0.05$ & $0.03$ & $0.00$ & $0.004$ & $-0.003$ {\scriptsize $[-0.006,\,+0.001]$} & $-0.002$ {\scriptsize $[-0.005,\,+0.000]$} \\
 &  & 1 & $0.02$ & $0.01$ & $0.00$ & $-0.002$ & $-0.004$ {\scriptsize $[-0.007,\,-0.002]$} & $-0.002$ {\scriptsize $[-0.005,\,+0.000]$} \\
\midrule
 & zero patience & 0.01 & $1.23$ & $0.78$ & $-0.01$ & $0.085$ & $-0.015$ {\scriptsize $[-0.016,\,-0.013]$} & $-0.012$ {\scriptsize $[-0.015,\,-0.009]$} \\
 &  & 0.1 & $0.93$ & $0.64$ & $0.01$ & $0.099$ & $-0.018$ {\scriptsize $[-0.022,\,-0.015]$} & $-0.017$ {\scriptsize $[-0.030,\,-0.004]$} \\
 &  & 0.3 & $0.41$ & $0.25$ & $0.00$ & $0.041$ & $-0.008$ {\scriptsize $[-0.011,\,-0.004]$} & $-0.013$ {\scriptsize $[-0.021,\,-0.005]$} \\
 &  & 0.6 & $0.13$ & $0.07$ & $0.00$ & $0.013$ & $-0.003$ {\scriptsize $[-0.006,\,-0.000]$} & $-0.003$ {\scriptsize $[-0.008,\,+0.003]$} \\
 &  & 1 & $0.05$ & $0.03$ & $0.00$ & $0.007$ & $-0.001$ {\scriptsize $[-0.003,\,+0.001]$} & $-0.000$ {\scriptsize $[-0.002,\,+0.001]$} \\
\midrule
Asymmetric, rival price hidden & patient & 0.01 & $0.86$ & $0.01$ & $0.00$ & $0.000$ & $-0.018$ {\scriptsize $[-0.027,\,-0.009]$} & $+0.000$ {\scriptsize $[+0.000,\,+0.000]$} \\
 &  & 0.1 & $0.38$ & $0.00$ & $0.00$ & $0.000$ & $-0.006$ {\scriptsize $[-0.012,\,+0.001]$} & $+0.000$ {\scriptsize $[+0.000,\,+0.000]$} \\
 &  & 0.3 & $0.15$ & $0.00$ & $0.00$ & $0.000$ & $-0.002$ {\scriptsize $[-0.005,\,+0.001]$} & $+0.000$ {\scriptsize $[+0.000,\,+0.000]$} \\
 &  & 0.6 & $0.06$ & $0.00$ & $0.00$ & $0.000$ & $-0.001$ {\scriptsize $[-0.003,\,+0.000]$} & $+0.000$ {\scriptsize $[+0.000,\,+0.000]$} \\
 &  & 1 & $0.01$ & $-0.01$ & $0.00$ & $0.000$ & $+0.000$ {\scriptsize $[-0.002,\,+0.002]$} & $+0.000$ {\scriptsize $[+0.000,\,+0.000]$} \\
\midrule
 & zero patience & 0.01 & $1.65$ & $-0.01$ & $0.00$ & $0.000$ & $-0.009$ {\scriptsize $[-0.010,\,-0.008]$} & $+0.000$ {\scriptsize $[+0.000,\,+0.000]$} \\
 &  & 0.1 & $0.93$ & $0.00$ & $0.01$ & $0.000$ & $-0.017$ {\scriptsize $[-0.019,\,-0.015]$} & $+0.000$ {\scriptsize $[+0.000,\,+0.000]$} \\
 &  & 0.3 & $0.38$ & $0.00$ & $0.00$ & $0.000$ & $-0.008$ {\scriptsize $[-0.012,\,-0.005]$} & $+0.000$ {\scriptsize $[+0.000,\,+0.000]$} \\
 &  & 0.6 & $0.13$ & $0.01$ & $0.00$ & $0.000$ & $-0.003$ {\scriptsize $[-0.005,\,-0.001]$} & $+0.000$ {\scriptsize $[+0.000,\,+0.000]$} \\
 &  & 1 & $0.06$ & $0.00$ & $0.00$ & $0.000$ & $-0.001$ {\scriptsize $[-0.002,\,-0.000]$} & $+0.000$ {\scriptsize $[+0.000,\,+0.000]$} \\
\bottomrule
\end{tabular}
}
\end{table}

\begin{table}[H]
\centering\small
\caption{Profit gain from the best affine unilateral deviation found, averaged over noise levels within a seed. Means are pulled up by a few markets in which one firm had learned to price itself out, so we also give medians (firm 1 / firm 2). Twins are scored on patient, discounted profit, which they were not trained to maximise.}
\label{tab:deviations}
\resizebox{\linewidth}{!}{\begin{tabular}{llcccc}
\toprule
 & & $\Delta$ & firm 1 gain (\%) & firm 2 gain (\%) & medians (\%) \\
\midrule
patient & Asymmetric & $0.459$ {\scriptsize $[0.400,\,0.518]$} & $12.8$ {\scriptsize $[10.5,\,15.0]$} & $14.5$ {\scriptsize $[7.9,\,21.2]$} & 8.9 / 7.4 \\
 & Both informed & $0.393$ {\scriptsize $[0.335,\,0.451]$} & $6.9$ {\scriptsize $[5.3,\,8.5]$} & $13.6$ {\scriptsize $[0.4,\,26.8]$} & 4.1 / 5.0 \\
 & Asymmetric, rival price hidden & $0.225$ {\scriptsize $[0.192,\,0.258]$} & $14.1$ {\scriptsize $[9.4,\,18.9]$} & $15.2$ {\scriptsize $[-0.1,\,30.6]$} & 7.4 / 1.5 \\
 & Neither informed & $0.216$ {\scriptsize $[0.080,\,0.352]$} & $27.5$ {\scriptsize $[-6.8,\,61.9]$} & $19.2$ {\scriptsize $[7.2,\,31.3]$} & 5.5 / 9.3 \\
\midrule
zero patience & Asymmetric & $-0.134$ {\scriptsize $[-0.154,\,-0.114]$} & $25.8$ {\scriptsize $[19.5,\,32.1]$} & $32.2$ {\scriptsize $[23.3,\,41.2]$} & 19.5 / 22.4 \\
 & Both informed & $-0.137$ {\scriptsize $[-0.164,\,-0.111]$} & $21.4$ {\scriptsize $[14.7,\,28.1]$} & $27.4$ {\scriptsize $[19.4,\,35.4]$} & 14.1 / 18.0 \\
 & Asymmetric, rival price hidden & $-0.018$ {\scriptsize $[-0.047,\,0.011]$} & $16.1$ {\scriptsize $[12.0,\,20.2]$} & $0.7$ {\scriptsize $[0.4,\,1.1]$} & 9.0 / 0.3 \\
 & Neither informed & $-0.013$ {\scriptsize $[-0.038,\,0.012]$} & $24.0$ {\scriptsize $[9.6,\,38.5]$} & $16.2$ {\scriptsize $[-0.8,\,33.1]$} & 24.1 / 5.2 \\
\bottomrule
\end{tabular}
}
\end{table}

\section{Diagnostics}
\label{app:diag}

\paragraph{Convergence.} The average posted price in asymmetric markets rose from $1.65$ to $1.71$ over the second half of training, and from $1.61$ to $1.64$ in uninformed markets, so learning had slowed but not stopped.

\paragraph{Priced-out firms.} In $6$ of $320$ patient markets one firm earned less than a quarter of the competitive profit. Dropping these markets gives gaps of \exclBlind{} to uninformed markets, \exclInf{} to informed markets and \exclMsk{} to hidden-price markets.

\paragraph{Several resting points.} We restarted every frozen market from $25$ opening price pairs. In $14$ of $320$ the average price depended on the start by more than $0.05$.

\section{Robustness}
\label{app:robust}

\begin{table}[H]
\centering\small
\caption{Asymmetric markets at $\sigma_z=0.1$ under other settings ($10$ seeds each; baseline $20$). Columns 2--4 are differences in $\Delta$. No correction for multiple comparisons.}
\label{tab:robust}
\resizebox{\linewidth}{!}{\begin{tabular}{lcccccc}
\toprule
 & $\Delta$ & $-$ neither informed & $-$ both informed & $-$ price hidden & scramble effect & channel effect \\
\midrule
Baseline & $0.51$ {\scriptsize $[0.40,\,0.61]$} & $+0.29$ {\scriptsize $[+0.12,\,+0.46]$} & $+0.04$ {\scriptsize $[-0.11,\,+0.20]$} & $+0.32$ {\scriptsize $[+0.21,\,+0.42]$} & $-0.022$ {\scriptsize $[-0.039,\,-0.004]$} & $-0.018$ {\scriptsize $[-0.033,\,-0.003]$} \\
TD3 & $0.54$ {\scriptsize $[0.40,\,0.68]$} & $+0.19$ {\scriptsize $[+0.04,\,+0.34]$} & $+0.20$ {\scriptsize $[-0.08,\,+0.48]$} & $+0.34$ {\scriptsize $[+0.21,\,+0.46]$} & $-0.011$ {\scriptsize $[-0.019,\,-0.003]$} & $-0.004$ {\scriptsize $[-0.008,\,+0.000]$} \\
Wide network & $0.52$ {\scriptsize $[0.27,\,0.76]$} & $+0.18$ {\scriptsize $[-0.09,\,+0.46]$} & $+0.02$ {\scriptsize $[-0.26,\,+0.31]$} & $+0.22$ {\scriptsize $[+0.01,\,+0.43]$} & $-0.058$ {\scriptsize $[-0.115,\,-0.001]$} & $-0.031$ {\scriptsize $[-0.074,\,+0.012]$} \\
Doubled volatility & $0.37$ {\scriptsize $[0.25,\,0.50]$} & $+0.13$ {\scriptsize $[-0.08,\,+0.34]$} & $-0.08$ {\scriptsize $[-0.26,\,+0.09]$} & $+0.20$ {\scriptsize $[+0.06,\,+0.34]$} & $-0.047$ {\scriptsize $[-0.086,\,-0.008]$} & $-0.014$ {\scriptsize $[-0.035,\,+0.007]$} \\
Lower quality ($a=1$) & $-1.13$ {\scriptsize $[-2.14,\,-0.13]$} & $+1.77$ {\scriptsize $[-0.31,\,+3.85]$} & $-0.62$ {\scriptsize $[-1.80,\,+0.56]$} & $-0.43$ {\scriptsize $[-1.60,\,+0.75]$} & $-0.363$ {\scriptsize $[-0.746,\,+0.019]$} & $-0.209$ {\scriptsize $[-0.550,\,+0.132]$} \\
\bottomrule
\end{tabular}
}
\end{table}

We repeated the four conditions at $\sigma_z=0.1$ with TD3 \citep{fujimoto2018td3}, larger networks ($128$ units, batch $256$), doubled demand volatility and a lower quality level (Table~\ref{tab:robust}).

\paragraph{TD3, larger networks and doubled volatility.} The channel effect stays small, between $-0.004$ and $-0.031$, although with larger networks the interval reaches $-0.07$. In none of these settings do asymmetric markets clearly beat markets where both firms are informed. The gap to uninformed markets is positive in all three, but its interval excludes zero only under TD3. The gap to hidden-price markets is $0.20$ to $0.34$ and excludes zero in all three. It was also positive, though not significantly so, in the planned follow-up estimate. Being able to see the rival's price may thus raise profits more dependably than any other feature we vary, but this pattern was not among our hypotheses, and hiding the price removes every use of it, not only the informational one.

\paragraph{Lower quality.} At $a=1$ the index stops being useful. Joint monopoly earns only $8\%$ more than competition there, so $\Delta$ divides by a very small number ($0.005$, against $0.131$ in the baseline). Learning errors that cost a few per cent of profit become index values below $-1$. Patient learners earn less than competitive profits in every information condition in this setting. We report the row for completeness and draw no conclusion from it.

\paragraph{Reference implementation.} We also trained the project's original PyTorch learner, unmodified, in asymmetric and uninformed markets at $\sigma_z=0.1$ with three seeds each. It gives $\Delta=0.12,\,0.55,\,0.30$ and $0.21,\,-0.06,\,0.61$. These values fall within the range produced by our trainer, but three seeds are too few for more than a check against gross discrepancies.

\section{Reproducibility}

Code and data are available from the authors upon request. The materials include the analysis plan with its commit history, the trainer, the scoring code, per-market results and the script that generates every table, figure and headline comparison in this paper. The trainer is a C++ reimplementation of the project's reference PyTorch learner. Its gradients, demand anchors and frozen rollouts are tested against the reference code.

\end{document}